\documentclass{article}
\usepackage{iclr2027_conference,times}

\usepackage{amsmath,amsfonts,bm}

\def\eqref#1{equation~\ref{#1}}

\def\1{\bm{1}}

\DeclareMathAlphabet{\mathsfit}{\encodingdefault}{\sfdefault}{m}{sl}
\SetMathAlphabet{\mathsfit}{bold}{\encodingdefault}{\sfdefault}{bx}{n}

\usepackage{float}
\usepackage{hyperref}
\usepackage{url}
\usepackage{graphicx}
\usepackage{booktabs}
\usepackage{xcolor}
\usepackage{amsmath}
\usepackage{placeins}

\newcommand{\pass}[1]{pass@#1}

\title{Count the constraints, not the tests: \\ verifier diversity in reinforcement learning from execution feedback}

\author{Vicente Barros \And Luis Carlos Casanova Afonso \And Jorge Miguel Ferreira da Silva \AND
João Rafael Almeida \And José Luis Oliveira}

\iclrfinalcopy
\begin{document}

\maketitle
\lhead{}
\renewcommand{\headrulewidth}{0pt}

\begin{abstract}
Reinforcement learning from verifiable rewards~(RLVR) trains a code policy against a test suite, so what it can learn is bounded by the distinctions that suite draws. Practice summarises a suite by the number of tests it holds. If no sampled program separates two tests, they state the same constraint, and a reward computed from twenty of them still takes only two values. We measure the distinctions instead, grouping a suite's tests by the pass and fail column they produce over twenty programs from a fixed checkpoint, and counting the distinct columns, the effective constraint count. The gap is wide in practice: among generations that pass at least one test of a five test suite, three quarters pass all five, a share that barely moves across three different models. We then hold the tasks, the prompt and the test count fixed and vary only which three tests the reward reads, over $9{,}535$ tasks with $1{,}907$ held out, five selection rules and three seeds each. From the same checkpoint, \pass{1} rises from $9.5\%$ when the three tests come from one cluster to $11.0\%$ when they come from three while \pass{20} moves by $0.4$ points, so the gain is in single-attempt reliability. Every diverse seed stands above every seed of the redundant arm, of a redundant arm matched on pass rate and of a random draw. The result is for three tests per task on one benchmark of generated suites, where a generator rule sets the expected value of $46.5\%$ of the held out tests.
\end{abstract}

\section{Introduction}

Reinforcement learning from verifiable rewards is the standard way to post-train models for reasoning and coding~\citep{shao2024deepseekmath,guo2025deepseekr1}. When a policy is trained against a verifier, it can learn only what that verifier can tell apart. In code generation, the verifier is a test suite, and the reward depends on which tests pass, which makes the suite the place to ask what the verifier itself contributes. Previous work in the area selects the training tests by their number, by the coverage they reach, by their source or by their behaviour on sampled programs. In these works a program is scored on the selected suite as a whole, so how the number of distinct constraints among a fixed number of tests changes a reward that counts the tests passed is left open.

In our pipeline a quantised 7B teacher writes the test specifications with the derived task descriptions, and a deterministic renderer turns each specification into a JUnit suite. On the original suites a teacher implementation that passes every test is required and then discarded, and the redesigned suites of the main experiment only have to compile against a stub of the class (Section~\ref{sec:verification}). A 1.5B student model trains against the generated suites without seeing a solution, so the supervision delivers a specification and a grader instead of an answer.

The intuitive initial approach to measure how much a suite constrains an implementation is the number of tests it contains. We started with this approach, which proved to be a weak measure, since the tests can repeat one another: five tests can state the same constraints five times but the last four carry no new information. Therefore, we measure the constraints instead of tests: sampling generations from a fixed checkpoint and recording which tests each one passes, and every task yields a binary matrix. Two tests whose columns match cannot separate any two of those generations, so the constraint is written twice. Thus, the number of distinct columns is the effective constraint count.  Measured this way, the original suites, with five tests per task, behave as a single constraint, so we rebuilt the generator to produce twenty tests per task over classes whose methods branch. Across the 27{,}139 redesigned suites the median suite imposes three constraints, and only 40.6\% of suites show four or more distinct codewords~(Section~\ref{sec:count}). The measurement requires only the samples from a previous checkpoint, so it runs before any training compute is spent.

Establishing a correlation is not enough since tasks with many clusters differ from tasks with one in ways out of our control: difficulty and empty suites (Section~\ref{sec:main}). Therefore, we vary the diversity inside each task instead. Every arm trains on three tests per task with the same prompt. In the diverse arm the tests come from three different clusters and in the redundant arm from one. Further arms read two clusters, one cluster that varies under $\pi_0$ matched on pass rate, or three tests drawn at random. With the same tasks, warm start, hyperparameters and step counts, and three seeds per arm, \pass{1} on $1{,}907$ held out tasks rises from $9.5\%$ for the redundant arm to $11.0\%$ for the diverse arm against a start of $4.1\%$ while \pass{20} moves by $0.4$ points, and every diverse seed is above every seed of the redundant, matched redundant and random arms. The diverse and redundant arms tie equally often during training, and they differ in which programs the reward credits (Section~\ref{sec:mech}).

\paragraph{Contributions:}
\begin{enumerate}
    \item A verification only setting in which a $1.5$B student trains against JUnit suites rendered from test specifications written by a $7$B teacher and never sees a solution, together with the $27{,}682$ redesigned suites of twenty tests that the pipeline produces.
    
    \item A measurement of how many distinct constraints a suite imposes on a given policy, obtained by grouping its tests by the pass and fail column they produce over that policy's own samples. The relation is the indistinguishability of \citet{ammann2014minimal} computed against sampled programs instead of mutants, which \citet{ruan2026evolvecoder} and \citet{nunez2026cover} also use to filter tests, and with twenty tests per suite the median is three.

    \item A controlled experiment on identical tasks with the same number of training tests and the same prompt, in which drawing the three tests from three constraint clusters instead of one raises \pass{1} from $9.5\%$ to $11.0\%$ while \pass{20} moves by $0.4$ points, with every diverse seed above every seed of a redundant arm matched on pass rate and of a random draw.

    \item A description of which programs each reward credits, on samples of $\pi_0$ before training: a program that passes the three tests of the diverse arm passes the whole suite in $42.6\%$ of cases, more than four times as often as one that passes those of the redundant arm. A first order estimate through the weights of $\pi_0$ shows no larger first step for diverse tests.
\end{enumerate}

\section{Background and related work}
\label{sec:related}

The main objective of execution feedback is to convert execution results into usable gradients. Previous work tries to achieve this by credit assignment, learning a critic over unit test results~\citep{le2022coderl} and focusing on why the test fails instead of whether the test fails~\citep{liu2023rltf}. Later work focused on the feedback channel, adding compiler errors, shortening the exploration problem with a curriculum of code completion subtasks and crediting only the lines the tests actually execute~\citep{dou2024stepcoder}, and providing results across turns so the policy can repair~\citep{gehring2025rlef}. GRPO later removed the critic and made a rule-based pass or fail reward the dominant formulation~\citep{shao2024deepseekmath,guo2025deepseekr1}. The verifier is the one constant, human authored, fixed, and assumed adequate. In this work, we leave the optimizer as it is, focusing on varying the suite, since what a policy can learn is bounded by the differences its suites can make. 

Synthetic data generation emerges to remove the need for human training data. Prior work establishes execution as a sufficient filter, using generated tests to accept instruction data, to verify the solution and test triples and to rank candidate programs~\citep{wei2024magicoder,wei2024selfcodealign,kodcode2025,chen2023codet}.

Limited suites inflate measured performance and distort the reward under RLVR~\citep{ma2025saga}, verifier precision and recall change what the trained model learns~\citep{he2026hardtestgen}. The tests can be more difficult, with less redundancy, by evolution, which keeps up to five tests from each set whose pass vectors coincide over a fixed pool of $64$ solutions from eight models~\citep{ruan2026evolvecoder}. They can also be synthesised against near correct faulty code, where candidate tests are clustered by their behaviour on those programs before representatives are kept~\citep{zhang2026robusttests}. With the budget fixed at about $40$ tests and a binary reward, this clustered selection alone adds about $1.5$ points on LiveCodeBench~\citep{zhang2026robusttests}. Concurrently, \citet{nunez2026cover} rank $32$ self-generated tests at each training step, placing last the invalid ones and those whose input or whose pass and fail column over the policy's samples repeats another's, and keep $16$. The kept tests reward only the test-writing role of the policy, and its coder role is still rewarded on every ground truth test. \citet{zhang2026leaky} ran a controlled experiment close to ours and reported that a hardened suite reduces the inflation but gets little capability at that scale. Programs have also been clustered by behaviour for ranking~\citep{li2022alphacode,chen2023codet}, and independent error patterns have been counted by matrix rank against a corpus of wrong submissions fixed in advance~\citep{luo2026tcbench}. In this work, the clusters come from samples of the initial checkpoint $\pi_0$, and the test term of the code reward is the fraction of the $k$ selected tests passed, so on the samples of $\pi_0$ the selection bounds how many values the reward can take. Within each task we vary only which $k$ tests the reward reads.

The main concern about RLVR is whether it adds capability or reallocates what a model already has. Prior work indicates that \pass{1} rises while \pass{k} at large $k$ does not~\citep{yue2025rlvrlimit}. \citet{shao2025spurious} show that, on some base models, gains survive rewards that carry no information about correctness, which breaks the inference from a better score to a better model. The boundary is contested, since longer training does move \pass{k}~\citep{liu2025prorl}. Our arms are matched on compute, so they are compared at a fixed budget.

In the software engineering area, our question is called test suite adequacy. Multiple answers appeared through time such as the usage of coverage criteria~\citep{zhu1997adequacy}, mutation score as proxy for fault detection~\citep{demillo1978hints}, and the removal of tests that covered nothing the remainder already covered~\citep{harrold1993minimization}. Furthermore, the same literature establishes the limits of its own proxies, since coverage correlates weakly with effectiveness~\citep{inozemtseva2014coverage} and redundancy among mutants increases the score a technique appears to earn~\citep{papadakis2016threats}. \citet{ammann2014minimal} call two tests \emph{indistinguished} when they kill precisely the same mutants, which is the equivalence relation we use. In this work, the reference set is twenty samples of the initial checkpoint $\pi_0$, and the partition is what we measure and then vary at a fixed test count.

GRPO stops learning when the samples in a group score alike. Since advantages are standardised within a group, such a group yields no gradient. The degeneracy is measured in $28$ to $45\%$ of training batches across five model scales on mathematical reasoning~\citep{he2026advantagecollapse}, and it sharpens as the group shrinks, achieving $0.69$ at four samples~\citep{nie2026gradientstarvation}. Prior work answers at the level of the algorithm by discarding the groups that carry no contrast and oversampling to replace them~\citep{yu2025dapo}, or adding a continuous term to split the same outcome groups~\citep{deng2026prismgrpo}. 

\citet{li2026passrate} state that pass rate shaping does not reliably improve the final performance, and \citet{wang2026beyondbinary} show that weighting by a number of tests passed biases the update toward easiest tests. Therefore, a denser test reward is not by itself an answer. In this work, the diverse and redundant arms tie equally often during training, and Section~\ref{sec:mech} measures which programs each reward credits.

Groups that carry no gradient have other answers. Curricula and difficulty filters choose which tasks enter training and favour those the policy sometimes solves and sometimes fails~\citep{foster2025lilo,bae2026onlinedifficulty}. Dynamic sampling chooses which groups enter the update~\citep{yu2025dapo}, and CURE and UTGen train a model to write new tests that expose faulty code~\citep{wang2025cure,prasad2025utgen}. Measurement outside RLVR handles uninformative and dependent items explicitly: item analyses of LLM benchmarks remove items that nearly every model answers correctly, whose correctness barely varies across models, or whose correlation with the total score is near zero~\citep{kipnis2025metabench}, items that depend on one another beyond the ability being measured violate local independence~\citep{yen1993localdependence}, and testlet models give such items a shared effect, since treating them as independent overestimates the precision of the measurement~\citep{bradlow1999testlet}. In active learning, query by committee asks the questions on which the models disagree~\citep{seung1992qbc}. In this work, we fix the task and the number of tests and change only which of the existing tests the reward reads. A task whose three selected tests are passed by all samples or by none ties the test term of its group, and a difficulty filter discards it. Our selection instead draws signal from the same task by reading tests from other clusters. The task and group methods above can therefore run on top of either arm, and on our axis the baseline is a random draw of $k$ tests from the same suite (Section~\ref{sec:main}).

\section{Setting}
\label{sec:setting}

\subsection{Verification only training}
\label{sec:verification}

The 7B parameter teacher model is quantised to 4 bits and generates tasks and TestSpecs in JSON. This acts like a DSL and is then deterministically rendered into a JUnit suite. The two task distributions of Section~\ref{sec:count} are checked differently. An original suite is kept only if an implementation written by the teacher compiles and passes every test, and that implementation is then discarded. A redesigned suite, the kind used in Section~\ref{sec:main}, is kept if it compiles against a stub of the class with the declared signatures. This check makes the suite callable and leaves open whether a program can pass all of it, and $52.0\%$ of the populated redesigned suites contain a test that no sampled program passes (Appendix~\ref{app:datagen}). Every arm is evaluated against the same suites, so a test that no program can pass lowers \pass{k} for every arm on the same tasks. \texttt{Qwen2.5-Coder-32B-Instruct} (AWQ), given up to three attempts that each see the compile errors and failing tests of the previous one, passes every test of $417$ of the $1{,}907$ held out suites of Section~\ref{sec:main}, and sampled 1.5B programs pass $86$ more.

Based on those suites, we derive the description from the required implementation API signature and that is used to train the student, \texttt{Qwen2.5-Coder-1.5B-Instruct}, with GRPO and a LoRA adapter~\citep{hu2022lora}. For GRPO, reward is given by

\begin{equation}
r=0.7 \cdot r_{\text{pass}} + 0.3 \cdot r_{\text{style}},
\end{equation}

where $r_{\text{pass}}$ is the fraction of the $k$ training tests the candidate passes, $r_{\text{style}}$ is a style score in $[0, 1]$ from Checkstyle 10.21.1, and a candidate that does not compile receives $r = -1$ instead.

$\pi_0$ is a second model trained on the original suites of Section~\ref{sec:count}, separate from the student of Appendix~\ref{app:teacher}. Its samples define the codewords and clusters of Sections~\ref{sec:count} and~\ref{sec:main}, and every run of Section~\ref{sec:main} starts from it, with its adapter merged into the base weights. The merged model has a \pass{1} of $4.1\%$ and a compile rate of $79.3\%$ on the $1{,}907$ held out tasks of Section~\ref{sec:main}. Programs are compiled with JDK 11.0.20.1, under which a program that uses the Spring classes of the sandbox does not compile (Appendix~\ref{app:training}).

\subsection{Constraints, signatures and effective constraint count}
\label{sec:formal}
 
\begin{figure}[ht]
\begin{center}
\includegraphics[width=\textwidth]{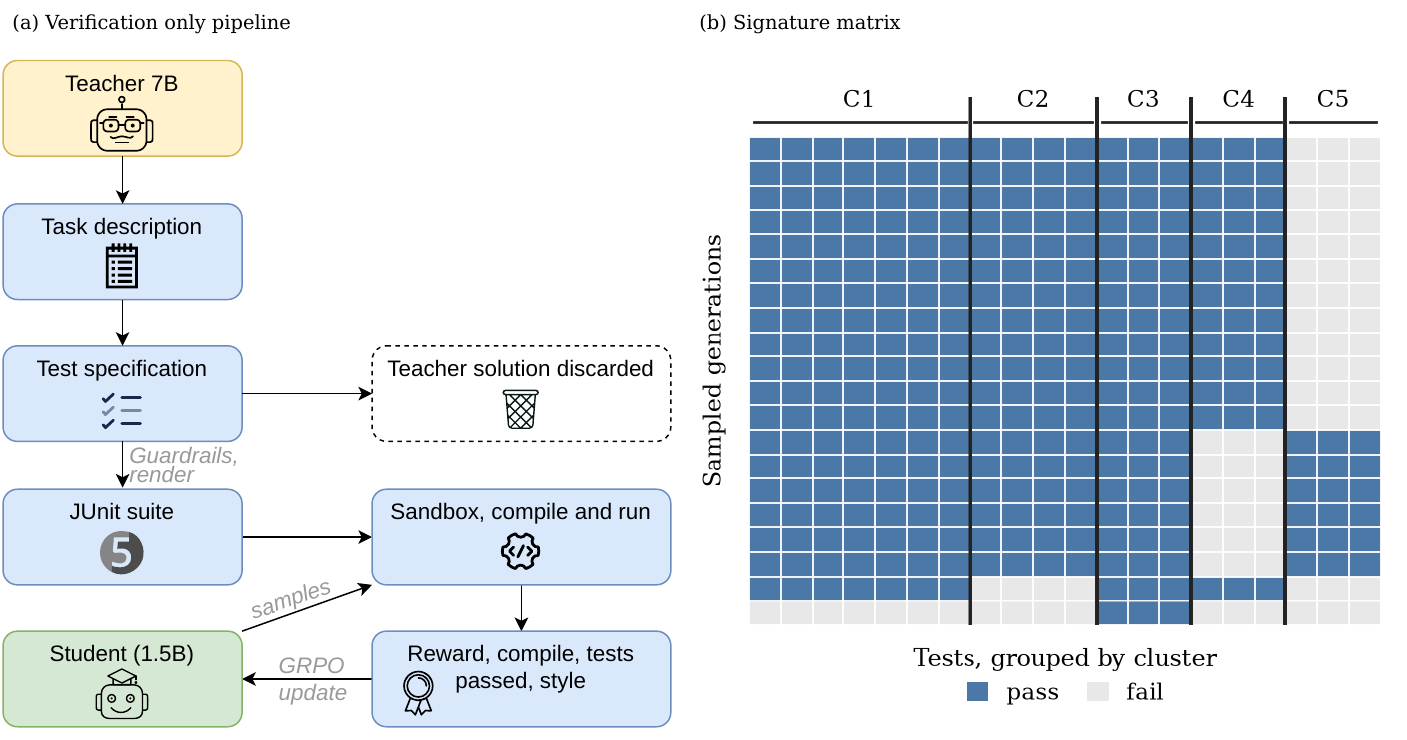}
\end{center}
\caption{Left, the verification only pipeline. A teacher writes tasks and test specifications, a teacher solution checks the original suites and is discarded, the redesigned suites are checked against a stub (Section~\ref{sec:verification}), and a student is trained with GRPO against the rendered suites. Right, the signature matrix of one task, rows are sampled generations, columns are tests. Tests with identical columns form one constraint cluster.}
\label{fig:overview}
\end{figure}

Consider a task $T$ with tests $t_1,\dots,t_m$. Sample twenty programs for it from the policy $\pi_0$ before training, keep the distinct programs that compile and run the tests, counting identical copies once, and record which tests each one passes in a signature matrix $S$ where rows correspond to the programs and columns are tests (Figure~\ref{fig:overview}, right). For example, if task $T$ is "invert the input string", three of the twenty programs compile and the suite has four tests, then
\begin{equation}
S=\begin{pmatrix}1&0&0&1\\1&1&0&1\\1&0&0&1\end{pmatrix},
\end{equation}
where program 1 passes $t_1$ and $t_4$ and fails $t_2$ and $t_3$.

Two tests with equal columns are redundant, since no sampled program separates them, and they form a cluster, the indistinguished tests of \citet{ammann2014minimal} with sampled programs in place of mutants. The same relation filters tests in~\citet{ruan2026evolvecoder}, over a fixed pool of solutions, and at each training step in~\citet{nunez2026cover}, over the policy's samples. We define the effective constraint count $c$ of a set of tests as its number of distinct columns, and a codeword as a distinct row. In the example $t_1$ and $t_4$ share the column $(1,1,1)$, so the suite has four tests but $c=3$, and programs 1 and 3 share a row, so there are two codewords. Adding a program can split a cluster but never merge two, so $c$ can only grow with the sample and every measured value is a lower bound on what a larger sample would give. The count matters because training does not read the whole suite. It reads a subset $T'$ of $k$ tests per task, with $k$ fixed in advance, and the test term of the pass reward of program $i$ is given by
\begin{equation}
r_{\mathrm{pass}}=\frac{1}{k}\sum_{t_j\in T'} S_{ij},
\end{equation}
the fraction of the $k$ tests it passes (the full training reward adds a compilation penalty and a style term, Section~\ref{sec:verification}). If the $k$ tests of $T'$ all lie in one cluster, every program passes all of them or none, so $r_{\mathrm{pass}}$ is $0$ or $1$. More generally, if the $k$ tests of $T'$ span $c$ clusters, each sampled program passes or fails every cluster as a block, so its $r_{\mathrm{pass}}$ is fixed by the subset of clusters it passes. Over the sampled programs, $r_{\mathrm{pass}}$ therefore takes at most $\min(2^c, k+1)$ distinct values. The number of clusters is a ceiling on the resolution of $r_{\mathrm{pass}}$, and the sizes of the clusters and the codewords the programs produce decide how much of it is reached. Programs sampled later in training can split a cluster, and for them only the bound of $k+1$ values holds. In the example, take $k=2$. With $T'=\{t_1,t_4\}$, both tests in the same cluster, programs $1$, $2$ and $3$ each pass both tests. So $r_{\mathrm{pass}}$ is $1$ and the three programs are indistinguishable to the reward. With $T'=\{t_1,t_2\}$, one test from each of two clusters, programs 1, 2 and 3 have corresponding $r_{\mathrm{pass}}$ of $\tfrac{1}{2}$, $1$ and $\tfrac{1}{2}$ and the reward now separates program 2 from the other two. Same $k$, same task, same programs, and only the second choice of $T'$ carries information. Distinct clusters can still give a single value. Take $k=3$ tests from three clusters and three programs whose rows over them are $(1,0,0)$, $(0,1,0)$ and $(0,0,1)$. The three columns differ, so $c=3$, yet every program has $r_{\mathrm{pass}}=\tfrac{1}{3}$ and the reward separates none of them. On the samples of $\pi_0$, the three tests the diverse arm of Section~\ref{sec:main} reads give one, two, three or four distinct values of $r_{\mathrm{pass}}$ in $8.8\%$, $45.2\%$, $37.5\%$ and $8.5\%$ of the $7{,}628$ training tasks, and the three tests of the redundant arm give one or two values in $25.0\%$ and $75.0\%$. The $8.8\%$ are cases like this example.

\section{Test count is not constraint count}
\label{sec:count}

\begin{figure}[ht]
\begin{center}
\includegraphics[width=0.9\textwidth]{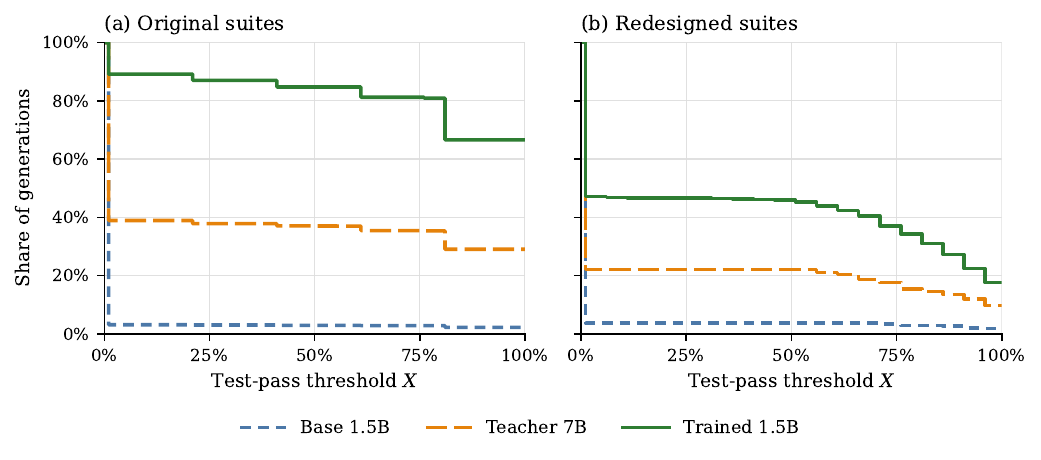}
\end{center}
\caption{Share of generations passing at least $X\%$ of the suite, for the base, teacher and trained models. (a) Original suites, 5 tests per suite and $8{,}300$ generations per model: a cliff followed by a plateau, so the tests are near redundant. Among the trained model's generations that pass at least one test, $75\%$ pass all of them. (b) Redesigned suites, 20 tests per suite and $1{,}020$ generations per model: a staircase, where each test eliminates generations the previous ones let through. The same share falls to $37\%$.}
\label{fig:survival}
\end{figure}

A suite of five tests is not the same thing as five constraints on the implementation. This means that if the tests all behave similarly, the suite will score the candidate on a single property, and the remaining four tests add nothing the first one did not already say. Figure~\ref{fig:survival} illustrates this on the original task distribution. By plotting the share of the $8{,}300$ generations that pass at least $X\%$ of their suite for each of the three models, we discover that the curve drops at the origin and stays flat across the remaining range except for the final $X = 100\%$ step. This indicates that almost no generation lands in between.

If we then condition on the generations that pass at least one test, the share that passes the entire suite is $70.5\%$ for the untrained base model, $74.7\%$ for the teacher, and $74.7\%$ for the trained student. The three models differ by more than an order of magnitude in compilation rates ($3.3\%$, $40.0\%$ and $92.1\%$ respectively) and by a factor of thirty in \pass{1} (Table~\ref{tab:original}, Appendix~\ref{app:teacher}). Despite these disparities, they agree to within $4.2$ points on conditional quality, which shows that what the suite does once a candidate compiles is a property of the suite not of the model under test. The same reading holds in the redesigned suites where redundancy was removed, see Figure~\ref{fig:survival}(b) where the curve descends in steps.

Whether the structure of the suite reaches the optimizer depends on the reward being piecewise. A candidate that fails to compile receives $-1.0$, and a candidate that produces an answer is scored with $0.7 \cdot r_{\text{pass}} + 0.3 \cdot r_{\text{style}}$. When most generations in a group fail to compile the compilation term dominates, no advantage is created within the group and the suite composition is never observed. Once most generations compile, the test term is what varies within a group and the suite is what the optimizer sees.

The redesigned dataset replaces single-expression utilities with classes whose methods branch and asks the generator for tasks that state boundaries, empty and missing cases and state transitions. Void methods are asserted through a non-void observer. When the teacher tests a void method without naming an observer, the generator calls a method of the class that returns a value and sets the expected value by a fixed rule: the last string passed, the first number, \texttt{true}, $1$ for a count, or \texttt{null}, \texttt{false} or $0$ after a removal. $46.5\%$ of the tests in the $1{,}907$ held out suites of Section~\ref{sec:main} come from this rule. Duplicate tasks are rejected by a normalised description signature, duplicate cases within a suite are rejected by both an exact scenario key and a literal-normalised behaviour key, an AST gate removes trivial and tautological assertions, and every suite must compile against a signature-correct stub before it is accepted. Out of the initial $34{,}631$ suites produced, $6{,}949$ whose entire API is void were removed, leaving $27{,}682$ for analysis.

To measure how many constraints a suite imposes and thus get a measure of its quality, we sample twenty implementations per task, and for each distinct implementation that compiles and runs the tests, the binary vector of which tests it passes forms a codeword. Suites that have more distinct codewords are able to separate candidates along several distinct axes and a suite that admits one codeword does not separate any two sampled programs, whatever its test count.

\begin{figure}[t]
\begin{center}
\includegraphics[width=0.9\textwidth]{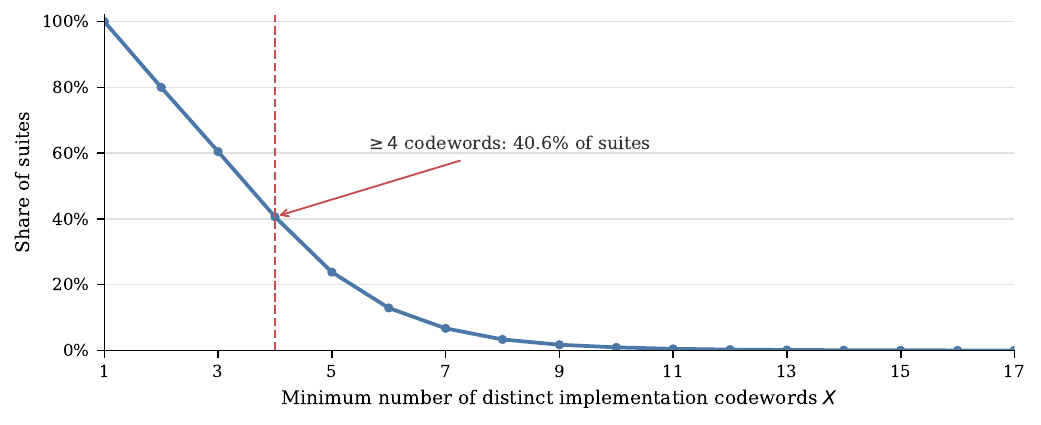}
\end{center}
\caption{Share of redesigned suites with at least $X$ distinct implementation codewords under the checkpoint used to select tasks ($27{,}139$ suites). The dashed line marks the diversity threshold of at least four codewords, met by $40.6\%$ of suites. The controlled experiment selects on the stricter column criterion described in the text, which leaves $9{,}535$ tasks.}
\label{fig:codeword-survival}
\end{figure}

Out of $27{,}682$ suites, $27{,}139$ suites produced at least one complete implementation. In Figure~\ref{fig:codeword-survival}, we have the result of suites that have at least two distinct codewords ($80.0\%$) and that number drops to $40.6\%$ for suites with at least four distinct codewords. The median suite admits three codewords, and the largest admits seventeen of a possible twenty.

\begin{table}[ht]
\caption{Effective constraint structure of the original and the redesigned task distributions.}
\begin{center}
\begin{tabular}{lcc}
\toprule
 & Original suites & Redesigned suites \\
\midrule
Suites analysed & 415 & 27{,}139 \\
Tests per suite (median) & 5 & 20 \\
Suites with $\geq 2$ distinct codewords & 39.7\% & 80.0\% \\
Suites with $\geq 4$ distinct codewords & 6.3\% & 40.6\% \\
Median effective constraints (columns) & 1 & 3 \\
Suites with $\geq 2$ distinct constraints & 44.6\% & 86.2\% \\
Suites with $\geq 4$ distinct constraints & 4.8\% & 45.4\% \\
\bottomrule
\end{tabular}
\end{center}
\label{tab:codewords}
\end{table}

\section{Tests from distinct clusters raise reliability}
\label{sec:main}

\subsection{Why a between population comparison is confounded}

The simplest way to test the importance of constraint diversity is to compare training on tasks whose suites admit many codewords to training on tasks whose suites only admit one. However, the two populations differ before any model runs. A logistic regression reads only surface features of the suite, such as the number of declared methods, the mix of assertion kinds and the use of setup calls. On the distribution as generated, it separates the $11{,}026$ suites that admit at least four codewords from the $17{,}680$ that admit at most two with a five-fold cross-validated AUC of $0.86$. 
  
  Without the all-void suites, the AUC is still $0.77$. In the low diversity group, $39.3\%$ of the suites declare an all-void API. In those suites, $95.5\%$ of the assertions are \texttt{assertDoesNotThrow}, which any implementation that runs without raising passes. We therefore hold the task fixed and vary only which of its tests the reward reads (Appendix~\ref{app:confound}).

\subsection{Within task design}

The population we study is built by sampling twenty implementations per task from $\pi_0$, grouping the tests of each suite by their exact pass/fail column across those implementations, and retaining the tasks whose suites contain at least three such columns each holding at least three tests. From the original $27{,}682$ tasks, only $9{,}535$ survive this filter. Tasks were then divided $80/20$ by a seeded shuffle of the sorted task identifiers into $7{,}628$ training and $1{,}907$ validation tasks. Every arm trains on the same $7{,}628$ tasks with $k = 3$ tests per task.

We then sampled tests from the clusters. The redundant arm takes all three from one cluster with at least three tests, drawn at random with a fixed seed. The diverse arm keeps one of those three and adds one test from each of two other clusters, also at random, so the two arms share exactly one test per task. The two-cluster arm reads the shared test, the second test of the redundant arm and the second test of the diverse arm. The random arm draws three of the twenty tests uniformly, which reach one, two or three clusters in $7.7\%$, $54.2\%$ and $38.1\%$ of tasks, $2.3$ on average. The matched redundant arm takes three tests from one cluster of at least three tests that varies under $\pi_0$, the cluster whose $\pi_0$ pass rate is closest to the mean pass rate of the three clusters of the diverse arm, $0.11$ apart on average. Every arm sees the same prompt, which lists the method signatures of the full twenty test suite exactly as the evaluation prompt does. The number of tests, the tasks, the optimizer, the hyperparameters and the number of steps are held fixed at $11{,}442$ optimizer steps adding up to exactly three epochs, in every run, so the arms differ only in which three tests the reward reads.

Every run starts from $\pi_0$ and trains a new LoRA adapter. At the end, every trained arm is evaluated on the validation tasks, all twenty tests, sampling each implementation twenty times, with one sampling seed per task. To separate the effect from run to run variation, each arm is trained three times, with seeds $42$, $104171$ and $123456789$, producing fifteen distinct LoRA adapters whose hashes are listed in Appendix~\ref{app:training}. Uncertainty is quantified by a bootstrap paired at the level of the task, with $10{,}000$ resamples, as described in Appendix~\ref{app:stats}. The claim is judged on the diverse arm against the matched redundant arm, and it holds if the paired interval is above zero in each of the three seeds. A first version of this experiment, which started from the base model and gave each arm a prompt built from its own three tests, is reported in Appendix~\ref{app:first}.

\subsection{Results}

\begin{figure}[t]
\begin{center}
\includegraphics[width=0.9\textwidth]{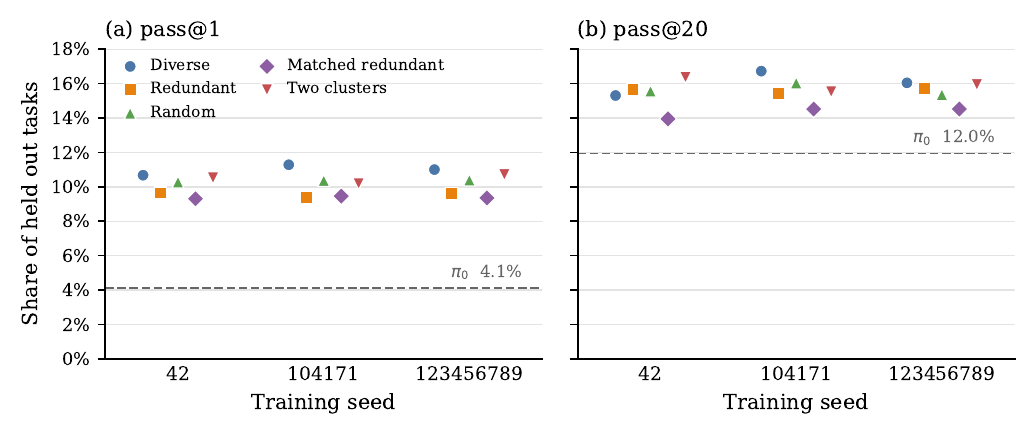}
\end{center}
\caption{\pass{1} (left) and \pass{20} (right) for each training seed of the five arms, with $\pi_0$ as a horizontal reference. Both panels share a vertical scale, so the two gaps are directly comparable. Against the redundant arm, the diverse arm moves \pass{1} by $1.4$ points and \pass{20} by $0.4$.}
\label{fig:main}
\end{figure}

\leavevmode Every diverse run produces a higher \pass{1} than every run of the redundant, matched redundant and random arms (Table~\ref{tab:main}, Figure~\ref{fig:main}). Paired by task, the diverse arm beats the matched arm by $1.4$, $1.8$ and $1.6$ points in the three seeds, with $95\%$ intervals of $[1.0, 1.7]$, $[1.4, 2.3]$ and $[1.3, 2.1]$, and it beats the redundant arm by $1.0$, $1.9$ and $1.4$ points. Under $\pi_0$ the redundant arm reads a constant cluster in $25.0\%$ of the training tasks, always passed in $10.1\%$ and always failed in $14.9\%$. The matched redundant arm reads none and still does no better than the redundant arm, at $-0.33$, $+0.08$ and $-0.25$ points, so constant clusters and pass rate do not explain the gap.

\pass{1} grows with the number of clusters the reward reads, by $0.76$ points per cluster in a least squares fit over the five arms. On average, most of the gain comes with the second cluster: the two-cluster arm beats the redundant arm by $0.9$, $0.8$ and $1.1$ points, and the third cluster adds $0.2$, $1.1$ and $0.3$ points, with an interval above zero in two of the three seeds. The random arm, which reads $2.3$ clusters on average, stays below the diverse arm by $0.4$, $0.9$ and $0.6$ points, with every interval above zero.

\pass{20} moves less, from $15.6\%$ for the redundant arm to $16.0\%$ for the diverse arm. Within twenty attempts, pooling the three seeds, the two arms solve nearly the same tasks: $318$ by both, $18$ by the diverse arm alone and $21$ by the redundant arm alone. The gain over the redundant arm is in single-attempt reliability on tasks both arms can solve. All twenty samples pass in $90$ tasks for the diverse arm against $55$ for the redundant arm, and $1.10$ of the $1.45$ points between the two arms come from tasks that $\pi_0$ never solved (Appendix~\ref{app:solved}). The matched redundant arm reaches fewer tasks, with a \pass{20} $1.7$ points below the diverse arm, and against it the counts are $292$, $44$ and $14$. The gain lies in the $417$ suites that the 32B model passes (Section~\ref{sec:verification}), where \pass{1} is $47.5\%$ for the diverse arm and $41.1\%$ for the redundant arm, while every arm stays below $0.8\%$ on the other $1{,}490$.
\begin{table}[t]
\caption{Controlled experiment on $1{,}907$ held out tasks, $20$ generations per task. Every arm starts from $\pi_0$, trains on the same tasks with three tests per task and the same prompt, and differs only in which tests the reward reads. Each cell is the mean over three training seeds, with the minimum and maximum across seeds in brackets. Differences are computed from unrounded means.}
\label{tab:main}
\centering
\footnotesize
\setlength{\tabcolsep}{3pt}
\begin{tabular}{lccccc}
\toprule
 & Clusters & \pass{1} (\%) & \pass{20} (\%) & Compile (\%) & Test pass (\%) \\
\midrule
$\pi_0$ & & 4.1 & 12.0 & 79.3 & 41.5 \\
Redundant & 1 & 9.5 [9.4, 9.6] & 15.6 [15.4, 15.7] & 98.8 [98.7, 98.8] & 63.7 [63.7, 63.7] \\
Matched redundant & 1 & 9.4 [9.3, 9.5] & 14.3 [13.9, 14.5] & 98.7 [98.7, 98.8] & 63.9 [63.7, 64.1] \\
Two clusters & 2 & 10.5 [10.2, 10.7] & 15.9 [15.5, 16.4] & 98.7 [98.6, 98.8] & 65.2 [64.7, 65.8] \\
Random & 2.3 & 10.3 [10.3, 10.4] & 15.7 [15.4, 16.0] & 98.8 [98.7, 98.9] & 65.9 [65.9, 65.9] \\
Diverse & 3 & 11.0 [10.7, 11.3] & 16.0 [15.3, 16.7] & 98.8 [98.8, 98.9] & 67.2 [66.7, 68.1] \\
\midrule
Diverse minus redundant & & $+1.4$ & $+0.4$ & $+0.1$ & $+3.5$ \\
Diverse minus matched & & $+1.6$ & $+1.7$ & $+0.1$ & $+3.4$ \\
\bottomrule
\end{tabular}
\end{table}

\section{\texorpdfstring{Which programs each reward credits}{Which programs each reward credits}}
\label{sec:mech}

\begin{figure}[ht]
\begin{center}
\includegraphics[width=0.9\textwidth]{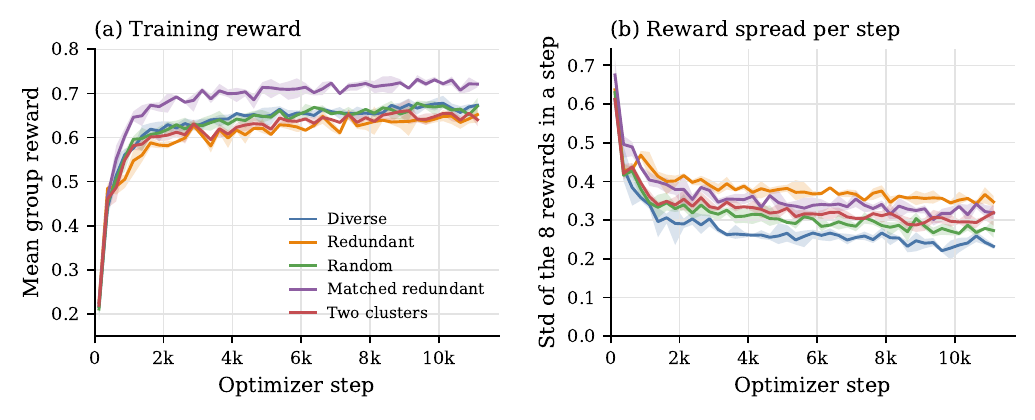}
\end{center}
\caption{Training dynamics of the five arms, averaged over the three training seeds, with the band spanning the minimum and maximum across seeds (250-step bins). (a) Mean training reward. Each arm is rewarded on its own three tests per task, so the reward levels are not comparable across arms and do not rank them. The arms are compared on the full held out suites. (b) Standard deviation of the reward over the eight answers of each step, four for each of two tasks.}
\label{fig:mech}
\end{figure}

The diverse and redundant arms do not differ in how often the optimizer receives a gradient. In the training logs, the share of GRPO groups whose four rewards are all equal is $42.3\%$ and $41.9\%$, averaged over training, and in the other arms it does not follow \pass{1}: $48.7\%$ for matched redundant, $40.9\%$ for random and $32.9\%$ for two clusters. The selection does change the ties on the samples of $\pi_0$ before training, where groups of four tie in $13.5\%$ of cases for the diverse arm and $19.0\%$ for the redundant arm, and in $20.4\%$ against $43.8\%$ on the test term alone. The logs do separate the spread of the reward over the eight answers of a step: $0.278$ for the diverse arm and $0.384$ for the redundant arm, with the other arms in between (Figure~\ref{fig:mech}b). A test term that takes more values differs by less between answers, so the spread tracks the resolution of the reward, not what the reward credits.

On the samples of $\pi_0$ that define the clusters, a program that passes the three tests the diverse arm reads passes all twenty in $42.6\%$ of cases ($95\%$ interval $[40.1, 45.2]$), against $21.0\%$ for random, $19.2\%$ for two clusters, $9.5\%$ for redundant and $8.8\%$ for matched redundant. Three tests from one cluster give full credit to programs that satisfy one constraint of a suite that holds several.

The same samples give the expected change in the probability of passing the whole suite after one small GRPO step from $\pi_0$: the mean, over all $4{,}845$ groups of four that the twenty samples of a task form, of the advantage under the training reward times passing all twenty tests. This mean is the covariance between the advantage and passing the whole suite, which is the first order change of that probability under a natural gradient step on a softmax policy~\citep{kakade2001natural}. It is $0.0218$ for the diverse arm, $0.0198$ for random, $0.0195$ for two clusters, $0.0160$ for redundant and $0.0156$ for matched redundant. The diverse value is $1.36$ times the redundant one, a difference of $0.0058$ ($95\%$ interval $[0.0052, 0.0065]$). Through the weights of $\pi_0$ the same step moves held out \pass{1} $0.83$ times as far with three clusters as with one ($95\%$ interval $[0.65, 1.01]$), and a first order estimate on the checkpoints after $100$ optimizer steps gives the diverse runs $1.05$ times the change of the redundant runs ($[1.00, 1.08]$). The arms therefore come apart later in training, not at the first step (Appendix~\ref{app:network}). In the tasks where a sample of $\pi_0$ already passes the suite, the step through the weights is $1.48$ times as large with three clusters as with one ($[1.27, 1.71]$, groups whose four samples compile). Appendix~\ref{app:trained} compares the trained models on the tests each reward reads.

\section{Discussion and limitations}
\label{sec:discussion}

Measuring a suite costs less than training against it. The measurement reads twenty samples from a checkpoint that already exists and returns how many constraints the suite imposes on that policy.

\pass{20} separates the diverse and redundant arms by $0.4$ points while \pass{1} moves from $9.5\%$ to $11.0\%$, a pattern used to argue that RLVR redistributes probability inside a fixed reach~\citep{yue2025rlvrlimit}. The two arms solve nearly the same tasks within twenty attempts (Section~\ref{sec:main}), so the gain is in single-attempt reliability.

Section~\ref{sec:main} trains one student, \texttt{Qwen2.5-Coder-1.5B-Instruct}, from one initial checkpoint $\pi_0$, against suites from one teacher, in one language and on synthetic tasks, and it evaluates on the distribution it trains on. Thus, it does not show that the effect holds for larger or more recent models, for other model families, or for code in a real world codebase. The effect is small in absolute terms, $1.0$ to $1.9$ points of \pass{1} per seed over the redundant arm, though the paired intervals exclude zero (Appendix~\ref{app:stats}). Furthermore, the partition also depends on the checkpoint that produced it. Clusters are computed from twenty samples of $\pi_0$ and can only split as the sample grows, so every count reported here is a lower bound. The population is restricted as well. The controlled experiment uses only the $9{,}535$ of the $27{,}682$ tasks, $34.4\%$, whose suites hold at least three clusters of at least three tests, and the other $18{,}147$ tasks are outside it. The recommendation to measure a suite before training is also untested, since suites with few codewords cannot serve as a control (Appendix~\ref{app:confound}). The redesigned suites are only checked to compile against a stub, so a suite may hold a test that no program can pass (Section~\ref{sec:verification}). A rule of the generator sets the expected value of $46.5\%$ of the held out tests, and Appendix~\ref{app:origin} splits the results by the origin of the test. Finally, nothing about the suite reaches the optimizer while compilation still controls the reward (Section~\ref{sec:count}).

\section{Conclusion}

What a policy learns from execution feedback is bounded by what its verifier can tell apart, and the number of tests does not measure that. The count that does is the number of distinct pass and fail columns the tests of a suite produce over twenty programs sampled from a fixed checkpoint. On the redesigned suites the median constraint count is three, over twenty tests. On the original suites it is one, over five. We hold the task, the prompt and the number of training tests fixed, and vary only which three tests the reward reads. From the same checkpoint, \pass{1} moves from $9.5\%$ with one cluster to $11.0\%$ with three while \pass{20} moves by $0.4$ points, and every diverse seed stands above every seed of a redundant arm matched on pass rate and of a random draw. The count needs only samples from a checkpoint that already exists.
Count the constraints, not the tests.

\subsection*{AI use statement}

AI models are part of the method. The dataset is generated by a model, and Section~\ref{sec:verification} describes it in full. The teacher model wrote every test specification, and for the original suites it also wrote the implementations used to check that each suite can be passed, which were then discarded. The redesigned suites were checked by compiling them against a stub. No task, suite or implementation on the dataset was written by a human. 

We used AI assistants for three further purposes, and the authors checked the output of each. We used them for retrieval and discovery, to find candidate related work and to locate the published version of each paper we cite. Every reference was then read by the authors, and each claim in Section~\ref{sec:related} was checked against a quotation from the cited paper. We used them to draft initial versions of some sections, which the authors rewrote, and to polish writing throughout, for grammar and consistency of terminology.

We did not use AI assistants for research ideation or execution. The research question, the experimental design, the training and the evaluation code, the runs, and the derivation in Section~\ref{sec:formal} are the authors' own work.

The authors verified and tested all code, confirmed every number in the paper against the experimental artifacts, and take responsibility for the content. 

\subsection*{Ethics statement}

This work involves no human subjects and no personal data. Every test suite and implementation in the dataset was written by a model (Section~\ref{sec:verification}), so the data is not scraped from repositories and contains no user content. The released dataset holds task descriptions and test suites, never a solution.

Training and evaluation compile and run model generated code, which is untrusted. Each completion is compiled and executed in an isolated temporary directory that is removed once the run finishes (Appendix~\ref{app:training}).

\subsection*{Reproducibility statement}

The paper carries what is needed to repeat the experiment. Appendix~\ref{app:datagen} describes the generation prompts, the guardrails that reject a task and the retention count at each stage. Appendix~\ref{app:training} gives the adapter configuration, the optimizer settings, the step count, the three training seeds and the SHA256 of each of the fifteen adapters of Section~\ref{sec:main}, and Appendix~\ref{app:first} those of the first experiment. Appendix~\ref{app:stats} gives the \pass{k} estimator, the paired bootstrap, the number of resamples and the percentiles we report.

An anonymous repository holds the generation pipeline, including the generator of the redesigned suites, the training and evaluation scripts, the bootstrap and the codeword analysis. The generator reproduces the $1{,}907$ held out suites of Section~\ref{sec:main} byte for byte. The repository is available at \url{https://anonymous.4open.science/r/autotesting-829E/}

\bibliography{iclr2027_conference}
\bibliographystyle{iclr2027_conference}

\appendix
\section{Pilot ablation on the number of training tests}
\label{app:pilot}

Before running the main experiment, we ran a smaller ablation on the original task distribution. A fixed pool of single method utility tasks was split deterministically into nine training and seven held out tasks, and three students were trained for 45 optimizer steps each with rewards reading the first one, three or five cases of a five case suite. All three were then scored against the full suites. The three conditions are indistinguishable. \pass{1} is $10.7\%$ at $k=1$, $11.8\%$ at $k=3$ and $10.7\%$ at $k=5$, with compilation near $17\%$ in all three, while the untrained baseline sits at $5.7\%$.

\section{The between population confound}
\label{app:confound}

This appendix expands the argument of Section~\ref{sec:main} that the two
codeword populations cannot serve as treatment and control.

The contrast is between the suites admitting at most two codewords (G2) and those that admit at least four (G1), taking the distribution as generated, before the all-void suites are removed. G2 holds $17{,}680$ suites while G1 holds $11{,}026$, the $5{,}382$ suites admitting exactly three fall between the two and enter neither and the $543$ with no compiling implementation are also excluded. Out of G2, $6{,}949$ suites, or $39.3\%$, declare an entirely void API, so the suite has no non-void method to observe a mutation through. That leaves the DSL with only two assertions: $95.5\%$ of its assertions are \texttt{assertDoesNotThrow} and the remaining $4.5\%$ are \texttt{assertThrows}, and $83.8\%$ of these suites use \texttt{assertDoesNotThrow} exclusively. Those suites admit exactly one codeword by construction, since any implementation that runs without raising passes all twenty tests.

G2 suites use fewer distinct assertion kinds, rely more heavily on setup calls, and declare fewer distinct return types. Individually these give AUCs of $0.78$, $0.73$ and $0.70$. A logistic regression over the surface feature set reaches a five-fold cross-validated AUC of $0.86$ and falls to $0.77$ once the all-void suites are removed. Membership is thus largely predictable without executing anything, which is precisely what a valid control group must not permit.

G2 is a population of suites that cannot discriminate since the all-void suites cannot fail a non-throwing implementation at all. Among the $10{,}731$ G2 suites that do declare a non-void method, $28.6\%$ have every test passed by all twenty sampled implementations and $57.4\%$ of their tests on average are never failed by any implementation, while a further $3.2\%$ are uniformly failed, meaning no sampled implementation passed a single test. The equivalent values for G1 are $0\%$ uniformly passed and $11.2\%$ of tests never failed. Therefore, by training against G2 we would be training against a reward that is constant on a large share of its tasks.

Restricting G2 to suites that admit a single codeword leaves $12{,}382$ suites, of which $56.1\%$ are all-void, raises the classifier to an AUC of $0.93$, and raises the share of uniformly passed non-all-void members from $28.6\%$ to $56.6\%$. We then report the looser threshold in the main text as the conservative choice.

We read this as a data quality finding, and these suites cannot serve as a control condition. A suite whose assertions cannot fail carries no constraint regardless of how many tests it contains, and the right response is to exclude such suites and to vary diversity inside tasks that do constrain, which is the design of Section~\ref{sec:main}.

\section{Data generation and guardrails}
\label{app:datagen}

The generator is asked for classes of two or three instance methods whose contracts state boundaries, empty and missing cases and state transitions, and which admit at least twenty behaviourally distinct tests. It outputs a test specification under a JSON schema that fixes the admissible types, assertions and number of cases, and a deterministic renderer turns it into a JUnit suite.

Each case is validated individually and it may only call methods named in the task, with the declared arity and literal inputs of the declared types. A void method must be observed through a declared non-void method, so an all-void API cannot be asserted. An AST pass rejects assertions that cannot fail, such as \texttt{assertTrue(true)} or \texttt{assertEquals(x, x)}. Duplicate tasks are rejected by a normalised description signature, and duplicate cases by an exact key and by a key that normalises literals, so renaming a value does not readmit a case. Cases accumulate over up to four attempts, the selection covers every declared method, and every suite must compile against a stub of the class with the declared signatures. No implementation is required to pass a redesigned suite. The teacher implementation check of Section~\ref{sec:verification} applies to the original suites only.

Of $107{,}684$ candidate tasks, $34{,}631$ are accepted ($32.2\%$). Most rejections, $88.1\%$, come from the generator running out of behaviourally distinct cases before reaching twenty while invalid JSON accounts for $7.7\%$ and failure to compile against the stub for $4.2\%$. Removing the $6{,}949$ all-void tasks leaves the $27{,}682$ suites of Section~\ref{sec:count}, the split is detailed in Appendix~\ref{app:confound}. The stub check makes the suite callable and leaves open whether a program can pass all of it: $52.0\%$ of populated suites contain a test no sampled program passes. These tests form one cluster that no sampled program satisfies.

Compared with the original suites, which held five cases per task with no requirement that they differ, the redesigned suites raise the median effective constraint count from one to three and the share of suites with at least four codewords from $6.3\%$ to $40.6\%$ (Table~\ref{tab:codewords}).

\section{Training and evaluation details}
\label{app:training}

The runs of Section~\ref{sec:main} merge the LoRA adapter of $\pi_0$ into the weights of \texttt{Qwen2.5-Coder-1.5B-Instruct} and train a new LoRA adapter with a rank of $16$, $\alpha = 32$, dropout $0.05$, applied to the attention projections, which leaves $4{,}358{,}144$ trainable parameters, or $0.28\%$ of the model. Optimisation is GRPO with four generations per prompt, a per device batch of one, gradient accumulation of eight, learning rate $10^{-5}$, KL coefficient $\beta = 0.04$, \texttt{bfloat16} and gradient checkpointing, with completions capped at $1024$ tokens and no cap on the prompt. The reward is $-1.0$ for a candidate that fails to compile and $0.7 \cdot r_{\text{pass}} + 0.3 \cdot r_{\text{style}}$ otherwise. Every run covers three epochs of its $7{,}628$ task training set, which is $11{,}442$ optimizer steps, and this is identical across all fifteen runs. The merged weights are stored in \texttt{bfloat16}. Against $\pi_0$ with its adapter unmerged, on the same GPU and with the same sampling seeds, the merged model has the same \pass{1} ($-0.05$ points, $95\%$ interval $[-0.13, 0.03]$) and compiles $0.39$ points less. Each run trained in chained jobs of $48$ hours on one NVIDIA A100 80GB, resuming from its latest checkpoint with the adapter weights checked against the saved ones and the optimizer, scheduler and random state restored. In the first experiment (Appendix~\ref{app:first}), the first redundant run of seed $123456789$ aborted, at a \pass{1} of $2.34\%$ and a compile rate of $55.6\%$, and was repeated.

Evaluation loads the merged $\pi_0$ once under \texttt{vLLM} with the arm's adapter applied, generates twenty completions per held out task at temperature $0.6$, with one sampling seed per task (Appendix~\ref{app:stats}), with at most $1024$ new tokens and a context of $2048$, then compiles each completion against the task's full twenty test suite and runs it under \texttt{JUnit} in an isolated temporary directory. A completion counts as compiling only if both the implementation and the suite compile, and \pass{1} is computed from the unbiased estimator over the twenty samples. Programs are compiled and run with JDK 11.0.20.1, the version used when the clusters were built. The Spring 6.2.2 classes of the sandbox need Java 17, so a program that uses them does not compile. Tests run on JUnit Platform 1.11.3, and the style score uses Checkstyle 10.21.1. With JDK 25, every run of Section~\ref{sec:main} keeps its \pass{1} and gains at most $0.02$ points of compilation, and $\pi_0$ gains $0.02$ points of \pass{1} and $0.78$ points of compilation.

The fifteen training runs ran on NVIDIA A100 80GB GPUs and every evaluation of Section~\ref{sec:main} on the same RTX PRO 6000 Blackwell model, so every arm met the same hardware. Table~\ref{tab:adapters} lists the adapters.

\begin{table}[h]

\caption{SHA256 of the LoRA adapter weights of the fifteen runs of Section~\ref{sec:main}. All fifteen reached $11{,}442$ optimizer steps, exactly three epochs.}
\label{tab:adapters}
\begin{center}
\small
\begin{tabular}{lll}
\toprule
Arm & Seed & SHA256 (first 16 hex) \\
\midrule
Diverse           & 42        & \texttt{f86f90bdfb1b9dd3} \\
Diverse           & 104171    & \texttt{376b1d6f4e4f5eb9} \\
Diverse           & 123456789 & \texttt{8e38b1efe96c63c2} \\
Redundant         & 42        & \texttt{6016a9cbc2bf51fa} \\
Redundant         & 104171    & \texttt{f3ef1b678a2611a9} \\
Redundant         & 123456789 & \texttt{35f76f9ab311b603} \\
Random            & 42        & \texttt{f18f4dbfa82b5b43} \\
Random            & 104171    & \texttt{05d196b5fe5b0841} \\
Random            & 123456789 & \texttt{6101dccaaada15ab} \\
Matched redundant & 42        & \texttt{624ea1c6f67d6504} \\
Matched redundant & 104171    & \texttt{6986b6f4f2ce17a9} \\
Matched redundant & 123456789 & \texttt{54bc03ba492418c4} \\
Two clusters      & 42        & \texttt{faa3b6ce53c2a595} \\
Two clusters      & 104171    & \texttt{a2e676a7be6e8d03} \\
Two clusters      & 123456789 & \texttt{0ace87070378a21c} \\
\bottomrule
\end{tabular}
\end{center}
\end{table}

\section{Statistical procedure}
\label{app:stats}

The \pass{k} is computed with the unbiased estimator of \citet{chen2021codex}, which for a task with $n$ samples of which $c$ pass all tests is
$1 - \binom{n-c}{k} / \binom{n}{k}$, averaged over tasks. With $n = 20$ samples per task this avoids the upward bias of taking the best of $k$ from a finite sample.

Uncertainty on the difference between arms is estimated by a bootstrap paired at the level of the task. Both arms are evaluated on the same $1{,}907$ held out tasks, so for each task we form the difference between the arms' per task pass rates, resample the $1{,}907$ tasks with replacement $10{,}000$ times, take the mean difference within each resample, and report the $2.5$ and $97.5$ percentiles. Pairing at the task is what the design supports. Sample $i$ of a task has the same sampling seed in every arm, so two arms can share random draws within a task. The bootstrap resamples whole tasks, so whatever the arms share stays inside the per-task differences.

Applied to \pass{1} in Section~\ref{sec:main}, the procedure gives, for the diverse arm against the matched redundant arm, $+1.4$ points with a $95\%$ interval of $[1.0, 1.7]$ for seed $42$, $+1.8$ with $[1.4, 2.3]$ for seed $104171$ and $+1.6$ with $[1.3, 2.1]$ for seed $123456789$, and against the redundant arm $+1.0$ with $[0.6, 1.5]$, $+1.9$ with $[1.5, 2.3]$ and $+1.4$ with $[1.0, 1.8]$. All six exclude zero. The task level differences are concentrated: against the matched redundant arm, the diverse arm is ahead on $9.2\%$ to $10.2\%$ of tasks and behind on $2.6\%$ to $3.4\%$, with the remaining tasks tied, which is expected when most held out tasks are solved by neither arm in any of the twenty samples.

Each task is sampled with its own seed, the first $15$ hexadecimal digits of the SHA256 of the evaluation seed and the task identifier, and sample $i$ of a task uses that seed plus $i$, so the samples of different tasks are independent. The first experiment (Appendix~\ref{app:first}) gave one seed to every batch of $256$ prompts, so sample $i$ of every task in a batch shared its random numbers. Measured against independent tasks, that sharing multiplies the variance of the paired difference by $0.96$, $0.81$ and $0.80$ in three sampling seeds, so the intervals of the first experiment hold. With one seed per task, $\pi_0$ as evaluated in the submission, a LoRA adapter on the base model, compiles $79.7\%$ of its answers instead of $76.9\%$, and its \pass{1} is $4.2\%$ instead of $4.1\%$. The runs of Section~\ref{sec:main} start from $\pi_0$ merged into the base weights, which compiles $79.3\%$. Merging costs these $0.4$ points (Appendix~\ref{app:training}).

\section{Teacher and student on the original suites}
\label{app:teacher}

Table~\ref{tab:original} compares the base model, the 4-bit teacher and the student on the $415$ original tasks, with twenty generations per task. They are the tasks among the first $4{,}463$ utility tasks whose identifier hashes below $0.1$, which the training script holds out, and none of their descriptions appears among the training tasks.

The student reaches a higher \pass{1} than the teacher, $66.6\%$ against $29.1\%$, and a similar \pass{20}, $77.6\%$ against $76.4\%$. The student compiles $92.1\%$ of its generations and the teacher $40.0\%$, and among the generations that compile, the share that passes the full suite is $72.3\%$ for the student and $72.6\%$ for the teacher. The \pass{1} gap therefore comes from compilation, and this comparison gives no evidence on whether the suite limits what the student learns.

In $43$ of the $415$ tasks the suite is identical to that of a training task with a reworded description. Without them the student reaches $64.0\%$ \pass{1} and the teacher $27.9\%$, and among the generations that compile $69.8\%$ and $70.7\%$ pass the full suite.

\begin{table}[h]
\caption{Base, teacher and student on the original suites, $415$ held out tasks, $20$ generations per task. The last column is the share of compiling generations that pass the full suite.}
\label{tab:original}
\centering
\small
\begin{tabular}{lcccc}
\toprule
 & \pass{1} (\%) & \pass{20} (\%) & Compile (\%) & Pass given compile (\%) \\
\midrule
Base 1.5B & 2.2 & 29.6 & 3.3 & 67.2 \\
Teacher 7B & 29.1 & 76.4 & 40.0 & 72.6 \\
Student 1.5B & 66.6 & 77.6 & 92.1 & 72.3 \\
\bottomrule
\end{tabular}
\end{table}

\section{First experiment: arms trained from the base model}
\label{app:first}

The submitted version of this paper reported a first run of the controlled experiment, with the diverse and redundant arms of Section~\ref{sec:main} and three seeds each. It differed from Section~\ref{sec:main} in three ways. Every run trained a new LoRA adapter on the base model, \texttt{Qwen2.5-Coder-1.5B-Instruct}, which reaches a \pass{1} of $0.19\%$ and a compile rate of $3.75\%$ on the held out tasks, and $\pi_0$ only defined the clusters. The training prompt listed the method signatures that the three selected tests call, so the prompts of the two arms differed in $6{,}315$ of the $7{,}628$ training tasks ($82.8\%$), with $2.50$ methods listed for the diverse arm and $1.59$ for the redundant arm, of $2.76$ declared. The evaluation gave one sampling seed to every batch of $256$ prompts (Appendix~\ref{app:stats}).

\begin{table}[ht]
\caption{First experiment, from the base model, on the $1{,}907$ held out tasks of Section~\ref{sec:main}, $20$ generations per task. Each cell is the mean over three training seeds, with the minimum and maximum across seeds in brackets. Differences are computed from unrounded means.}
\label{tab:first}
\centering
\small
\setlength{\tabcolsep}{4pt}
\begin{tabular}{lcccc}
\toprule
 & \pass{1} (\%) & \pass{20} (\%) & Compile (\%) & Mean test pass (\%) \\
\midrule
Base model, start & 0.2 & 1.8 & 3.8 & 2.1 \\
Redundant & 7.1 [6.7, 7.4] & 14.2 [14.0, 14.4] & 98.1 [98.0, 98.1] & 62.1 [61.7, 62.3] \\
Diverse & 10.0 [9.6, 10.2] & 15.0 [14.9, 15.0] & 98.2 [98.2, 98.3] & 65.3 [65.1, 65.7] \\
\midrule
Diverse minus redundant & $+2.9$ & $+0.7$ & $+0.2$ & $+3.2$ \\
\bottomrule
\end{tabular}
\end{table}

Table~\ref{tab:first} gives the result. The diverse arm reached a \pass{1} of $10.0\%$ against $7.1\%$, with paired intervals of $[2.8, 4.0]$, $[2.3, 3.5]$ and $[1.7, 2.8]$ for the three seeds, and \pass{20} moved by $0.7$ points. Within twenty attempts, pooling the seeds, $292$ tasks were solved by both arms, $25$ by the diverse arm alone and $18$ by the redundant arm alone. In the training logs, the share of groups whose rewards tie was $30.0\%$ for the diverse arm and $29.8\%$ for the redundant arm, and the spread of the reward over the eight answers of a step was $0.433$ against $0.514$. The first redundant run of seed $123456789$ aborted, at a \pass{1} of $2.34\%$ and a compile rate of $55.6\%$, and was repeated. Table~\ref{tab:first} reports the repeat. Table~\ref{tab:adapters-first} lists the six adapters of this experiment, with the GPU and the SHA256 of each.

The prompt accounts for part of the gap. With the start from the base model, the evaluation of this appendix and the prompt of the full suite in both arms, seed $42$ gives $10.18\%$ for the diverse arm and $8.01\%$ for the redundant arm, a paired difference of $2.2$ points with a $95\%$ interval of $[1.7, 2.6]$, against $3.4$ for the same seed in Table~\ref{tab:first}. The full prompt leaves the diverse arm where it was ($+0.04$ points, $[-0.18, 0.26]$) and raises the redundant arm by $1.27$ points ($[0.89, 1.68]$), which had seen fewer methods in its prompt.

\begin{table}[H]
\caption{SHA256 of the LoRA adapter weights of the first experiment. All six reached $11{,}442$ optimizer steps, exactly three epochs, and the two arms of a seed were trained on the same GPU model.}
\label{tab:adapters-first}
\begin{center}
\small
\begin{tabular}{llll}
\toprule
Arm & Seed & GPU & SHA256 (first 16 hex) \\
\midrule
Diverse   & 42        & RTX PRO 5000 Blackwell & \texttt{666a3a20bac21647} \\
Diverse   & 104171    & RTX PRO 5000 Blackwell & \texttt{cb11d4dc2b2e2b67} \\
Diverse   & 123456789 & RTX A6000              & \texttt{c74a56e3388f23da} \\
Redundant & 42        & RTX PRO 5000 Blackwell & \texttt{1b0119254103a94a} \\
Redundant & 104171    & RTX PRO 5000 Blackwell & \texttt{439408c55fbd171d} \\
Redundant & 123456789 & RTX A6000              & \texttt{5c433d0ebff0628e} \\
\bottomrule
\end{tabular}
\end{center}
\end{table}

\section{Two more models trained from their released weights}
\label{app:models}

Two further experiments train other models from their released weights, with the same $7{,}628$ tasks, prompt, hyperparameters and $11{,}442$ steps as Section~\ref{sec:main}. Each arm reads the same three tests per task as with $\pi_0$, so the tests were chosen on the clusters of $\pi_0$, and we did not recompute the clusters on samples of the new models. The evaluation follows Section~\ref{sec:main}, with the $1{,}907$ held out tasks, twenty samples per task and one sampling seed per task. \texttt{Qwen3-1.7B} is a more recent model from the family of the student, trained with thinking disabled. \texttt{deepseek-coder-1.3b-instruct} comes from another developer and another model family. Qwen3 has two training seeds, $42$ and $104171$, and DeepSeek one, $42$. The samples of the released DeepSeek model and of both Qwen3 arms with seed $104171$ were drawn on an RTX A6000 and all others on an RTX PRO 6000 Blackwell, so the arms of a seed always share the GPU model. Table~\ref{tab:models} gives the results.

The diverse arm beats the redundant arm on both models and in every seed. Paired by task, it gains $3.2$ and $2.9$ points of \pass{1} on Qwen3 with seeds $42$ and $104171$, with $95\%$ intervals of $[2.5, 3.9]$ and $[2.2, 3.5]$, and $1.9$ points on DeepSeek, with $[1.5, 2.4]$. On DeepSeek it also beats the matched redundant arm by $1.8$ points ($[1.4, 2.2]$), and the matched redundant arm does no better than the redundant arm ($+0.2$, $[-0.1, 0.5]$), as with $\pi_0$. Over the released model, the diverse arm gains about $2.5$ times as much as the redundant arm on Qwen3, in both seeds, and $1.32$ times as much on DeepSeek, against $1.2$ to $1.4$ times with $\pi_0$. As with $\pi_0$, the gain lies in the $417$ suites that the 32B model passes (Section~\ref{sec:verification}). There \pass{1} is $42.0\%$ against $27.7\%$ on Qwen3 with seed $42$ and $39.1\%$ against $26.4\%$ with seed $104171$, and $48.7\%$, $42.3\%$ and $41.0\%$ for the diverse, matched redundant and redundant arms on DeepSeek, while every arm stays below $1\%$ on the other $1{,}490$ tasks. Unlike with $\pi_0$, the diverse arm also reaches more tasks on Qwen3, with a \pass{20} of $13.4\%$ against $9.9\%$ with seed $42$ and $12.3\%$ against $9.7\%$ with seed $104171$ (paired intervals $[2.6, 4.5]$ and $[1.7, 3.5]$). On DeepSeek, \pass{20} moves less than \pass{1} against the redundant arm ($+0.8$, $[0.1, 1.5]$), and the matched redundant arm again reaches fewer tasks. Scoring every run with JDK 25 instead of JDK 11 changes \pass{1} by less than $0.01$ points.

DeepSeek has a single seed, and the tests of both models come from the clusters of $\pi_0$. These runs therefore show that the tests selected on $\pi_0$ also help these two models. They do not show how the clusters of those models would split the same suites.

\begin{table}[H]
\caption{Two more models trained from their released weights, on the $1{,}907$ held out tasks with $20$ generations per task. On Qwen3 each trained arm is the mean over two training seeds, with the minimum and maximum across seeds in brackets, and DeepSeek has one training seed. The tests of every arm were chosen on the clusters of $\pi_0$.}
\label{tab:models}
\centering
\small
\begin{tabular}{llccc}
\toprule
Model & Arm & \pass{1} (\%) & \pass{20} (\%) & Compile (\%) \\
\midrule
Qwen3 1.7B & Released model & 4.1 & 7.8 & 80.7 \\
 & Redundant & 6.1 [6.0, 6.3] & 9.8 [9.7, 9.9] & 95.6 [95.6, 95.6] \\
 & Diverse & 9.2 [8.9, 9.5] & 12.8 [12.3, 13.4] & 97.0 [97.0, 97.0] \\
\midrule
DeepSeek Coder 1.3B & Released model & 3.4 & 8.9 & 68.1 \\
 & Redundant & 9.5 & 14.9 & 98.5 \\
 & Matched redundant & 9.6 & 13.7 & 98.6 \\
 & Diverse & 11.4 & 15.7 & 98.9 \\
\bottomrule
\end{tabular}
\end{table}

\section{\texorpdfstring{The trained models on the tests each reward reads}{The trained models on the tests each reward reads}}
\label{app:trained}

Section~\ref{sec:mech} measures the reward on the samples of $\pi_0$, before training. Here we look at the fifteen trained models of Section~\ref{sec:main}, without new training or sampling. On the held out tasks, we rebuild the three tests that each arm would read, with the selection code and seed of the experiment. The clusters come from a separate evaluation of $\pi_0$ with twenty samples per task, so no sample is scored on a cluster it helped define, and $1{,}476$ of the $1{,}907$ tasks have at least three clusters of at least three tests. None of the fifteen models was trained on these tasks, and the prompt of every arm lists the method signatures of the whole suite and no test. A model therefore cannot tell which tests its reward reads, and its pass rate on them measures what the reward taught it. Table~\ref{tab:trained} gives the results.

The matched redundant model satisfies the kind of constraint its own rule selects as often as the diverse model. Paired by task and seed, the difference is $0.1$ points ($95\%$ interval $[-0.7, 1.0]$), and it stays within one point in each of four bins of the cluster's pass rate under $\pi_0$. The diverse model is ahead once several constraints must hold together, by $3.1$ points on three tests from three clusters ($[2.6, 3.7]$) and by $1.4$ points on the whole suite ($[1.1, 1.8]$). Over $\pi_0$ it gains $1.00$, $1.35$ and $1.30$ times as much as the matched redundant model on these three measures. The redundant model, whose cluster is constant in $25.0\%$ of training tasks, is already $2.9$ points behind on one cluster ($[2.2, 3.5]$). The matched redundant arm closes this gap and loses the same $1.4$ points on the whole suite. If its reward carried too little signal, the matched redundant model would also be behind on the constraint it reads. It is not, and it falls behind as soon as other constraints must hold as well.

The precision of Section~\ref{sec:mech} also holds after training. A held out program that passes the three tests of its own arm passes all twenty in $47.7\%$ of cases for the diverse model, $25.7\%$ for random, $24.0\%$ for two clusters, $12.4\%$ for redundant and $10.1\%$ for matched redundant. On the samples of $\pi_0$ scored here the same shares are $41.5\%$, $17.8\%$, $16.5\%$, $7.2\%$ and $6.6\%$, in the order of Section~\ref{sec:mech}. Clusters from a third evaluation of $\pi_0$ ($1{,}458$ tasks) give the same conclusions, with a difference of $0.8$ points ($[-0.1, 1.7]$) on one cluster.

\begin{table}[H]
\caption{Share of samples (\%) that pass three tests of one cluster chosen by the rule of the matched redundant arm, three tests from three clusters chosen by the rule of the diverse arm, and all twenty tests, on the $1{,}476$ held out tasks with at least three clusters of at least three tests. Each trained arm is the mean over its three training seeds.}
\label{tab:trained}
\centering
\small
\begin{tabular}{lccc}
\toprule
Model & One cluster & Three clusters & All twenty tests \\
\midrule
$\pi_0$ & 42.3 & 6.8 & 2.8 \\
Redundant & 71.8 & 15.6 & 7.5 \\
Matched redundant & 74.6 & 15.6 & 7.5 \\
Two clusters & 72.8 & 17.2 & 8.5 \\
Random & 73.9 & 17.3 & 8.4 \\
Diverse & 74.7 & 18.7 & 8.9 \\
\bottomrule
\end{tabular}
\end{table}

Table~\ref{tab:main} shows that the diverse models pass $3.5$ points more single tests than the redundant models, and Table~\ref{tab:difficulty} splits this gap by the difficulty of the test. The difficulty of a test is its pass rate under $\pi_0$, the share of the distinct programs of $\pi_0$ that compile and run the suite that pass it (Section~\ref{sec:formal}). The four arms other than the matched redundant arm read tests of the same difficulty. In each of them, $24.7\%$ to $25.4\%$ of the tests the reward reads on the training tasks are passed by fewer than $20\%$ of the $\pi_0$ programs and $14.5\%$ to $14.9\%$ by none, and the mean pass rate is $50.9\%$ to $51.4\%$. These arms differ in how many clusters the tests come from. On the held out tests of that lowest group, with the pass rate taken from the separate evaluation of $\pi_0$, the trained models pass $19.2\%$ with one cluster, $22.5\%$ with two, $24.9\%$ with a random draw and $27.6\%$ with three, against $5.1\%$ for $\pi_0$. The fifteen runs are ordered by the number of clusters their reward reads, without overlap, at $18.7\%$ to $20.0\%$ for the six runs that read one cluster, $21.3\%$ to $24.5\%$ for two clusters, $24.7\%$ to $24.9\%$ for random and $25.9\%$ to $30.2\%$ for diverse. Paired by task, the diverse arm is $8.4$ points above the redundant arm ($95\%$ interval $[7.4, 9.5]$) and $2.7$ points above random ($[2.3, 3.2]$). On the tests that at least $80\%$ of the $\pi_0$ programs pass, the five arms are within $1.6$ points.

The matched redundant arm changes the difficulty at a fixed number of clusters. It reads half as many tests of the lowest group as the redundant arm ($12.2\%$ against $25.4\%$) and no constant cluster, and it ends where the redundant arm ends, $0.2$ points apart on that group ($[-0.4, 0.8]$). The redundant arm does not lack hard tests. It reads as many as the diverse arm, three at a time from one cluster, so they reach $25.4\%$ of the tasks against $61.3\%$.

\begin{table}[H]
\caption{Single tests by their pass rate under $\pi_0$. Left, the tests each arm reads on the $7{,}628$ training tasks, with the number of clusters, the share (\%) of those tests that fewer than $20\%$ of the $\pi_0$ programs pass and the share (\%) of tasks in which the reward reads at least one such test. Right, the share of samples (\%) that pass a held out test, by the pass rate of the test in the separate evaluation of $\pi_0$ (the $1{,}904$ held out tasks in which a program of that evaluation compiles and runs the suite, $38{,}080$ tests). The pass rate under $\pi_0$ counts the distinct programs that compile, and the entries count every sample, so a sample that does not compile fails every test. Each trained arm is the mean over its three training seeds.}
\label{tab:difficulty}
\centering
\footnotesize
\setlength{\tabcolsep}{3pt}
\begin{tabular}{lccccccc}
\toprule
& \multicolumn{3}{c}{Tests read in training} & \multicolumn{4}{c}{Held out tests passed, by $\pi_0$ pass rate} \\
\cmidrule(lr){2-4} \cmidrule(lr){5-8}
Model & Clusters & Below $20\%$ & Tasks & Below $20\%$ & $20$ to $50\%$ & $50$ to $80\%$ & $80\%$ and above \\
\midrule
$\pi_0$ & & & & 5.1 & 29.7 & 53.9 & 71.8 \\
Redundant & 1 & 25.4 & 25.4 & 19.2 & 56.7 & 80.9 & 93.6 \\
Matched redundant & 1 & 12.2 & 12.2 & 19.3 & 58.9 & 80.9 & 92.5 \\
Two clusters & 2 & 24.9 & 44.8 & 22.5 & 58.0 & 81.8 & 94.1 \\
Random & 2.3 & 24.7 & 48.5 & 24.9 & 58.9 & 82.2 & 93.5 \\
Diverse & 3 & 24.8 & 61.3 & 27.6 & 60.3 & 82.9 & 94.0 \\
\bottomrule
\end{tabular}
\end{table}

\section{Held out tests by origin}
\label{app:origin}

Section~\ref{sec:count} describes the rule that writes the tests of void methods for which the teacher names no observer. Of the $38{,}140$ tests of the $1{,}907$ held out suites, $17{,}753$ ($46.5\%$) come from this rule, and the others take their call and their expected value from the teacher. Of the suites, $1{,}628$ hold at least one rule written test and $279$ hold none. This appendix splits the results of Section~\ref{sec:main} by the origin of the test.

Table~\ref{tab:origin} gives, for each origin, the share of the tests that the samples pass and the share of samples that pass every test of that origin in their suite, which is \pass{1} on those tests alone. Against the random arm, the diverse arm passes $1.8$ points more of the teacher specified tests ($95\%$ interval $[1.5, 2.1]$, and $[0.3, 0.8]$, $[1.5, 2.2]$ and $[2.6, 3.5]$ in the three seeds) and $1.2$ points more of the rule written tests ($[0.9, 1.6]$, with $+1.1$, $+3.1$ and $-0.6$ in the three seeds). Against the matched redundant arm it passes $3.9$ points more of the teacher specified tests ($[3.4, 4.4]$) and $3.3$ points more of the rule written tests ($[2.6, 4.0]$), with the interval above zero in each seed for both. Against the redundant arm the gain is mostly on the rule written tests, $6.7$ points ($[6.1, 7.4]$) against $0.4$ on the teacher specified ones ($[0.1, 0.7]$, below zero in seed 42).

\begin{table}[H]
\caption{Held out tests by origin, on the $1{,}907$ held out tasks with twenty samples per task. Left, the share (\%) of the tests of each origin that the samples pass. Right, the share (\%) of samples that pass every test of one origin in their suite. Teacher specified tests exist in $1{,}902$ suites and rule written tests in $1{,}628$. A sample that does not compile passes no test. Each trained arm is the mean over its three training seeds.}
\label{tab:origin}
\centering
\footnotesize
\begin{tabular}{lcccc}
\toprule
& \multicolumn{2}{c}{Tests passed} & \multicolumn{2}{c}{Every test of the suite passed} \\
\cmidrule(lr){2-3} \cmidrule(lr){4-5}
Model & Teacher specified & Rule written & Teacher specified & Rule written \\
\midrule
$\pi_0$ & 43.0 & 35.0 & 14.8 & 16.6 \\
Redundant & 54.8 & 67.1 & 20.7 & 37.6 \\
Matched redundant & 51.3 & 70.5 & 18.7 & 40.1 \\
Two clusters & 55.7 & 69.3 & 21.2 & 39.8 \\
Random & 53.4 & 72.6 & 20.1 & 43.5 \\
Diverse & 55.2 & 73.8 & 21.0 & 44.0 \\
\bottomrule
\end{tabular}
\end{table}

On the $279$ suites with no rule written test the rule cannot raise \pass{1} (Table~\ref{tab:norule}). There the diverse arm is $2.6$ points above the matched redundant arm ($[1.8, 3.4]$, and $[1.4, 3.4]$, $[1.4, 3.6]$ and $[2.0, 4.1]$ in the three seeds), $0.9$ above the redundant arm ($[0.1, 1.8]$) and level with the random arm ($-0.2$, $[-0.7, 0.4]$). On the two models of Appendix~\ref{app:models} it is ahead of the redundant arm by $4.8$ and $3.0$ points on Qwen3 ($[3.2, 6.5]$ and $[1.7, 4.4]$) and by $1.5$ on DeepSeek ($[0.4, 2.5]$), where it is also $3.5$ points above the matched redundant arm ($[2.4, 4.6]$). The gain of the diverse arm over the random arm comes from the $1{,}628$ suites that hold rule written tests, where it is $0.8$ points of \pass{1} ($[0.6, 1.0]$) and $2.1$ points of the teacher specified tests ($[1.8, 2.4]$, above zero in each seed). No test of the benchmark was written outside the pipeline, so the teacher specified tests are the closest it offers to independent tests.

\begin{table}[H]
\caption{\pass{1} (\%) on the $279$ held out suites with no rule written test, twenty samples per task. The first column is the model each run starts from, $\pi_0$ or the released weights. With $\pi_0$ each trained arm is the mean over its three training seeds. Differences in the text are computed from unrounded values.}
\label{tab:norule}
\centering
\footnotesize
\setlength{\tabcolsep}{4pt}
\begin{tabular}{lcccccc}
\toprule
Model & Start & Matched redundant & Redundant & Two clusters & Random & Diverse \\
\midrule
$\pi_0$ & 18.1 & 25.0 & 26.7 & 27.1 & 27.8 & 27.6 \\
Qwen3 1.7B, seed 42 & 16.0 & & 19.7 & & & 24.5 \\
Qwen3 1.7B, seed 104171 & 16.0 & & 20.2 & & & 23.2 \\
DeepSeek Coder 1.3B & 14.6 & 24.4 & 26.5 & & & 27.9 \\
\bottomrule
\end{tabular}
\end{table}

\section{The first step through the weights of the model}
\label{app:network}

Section~\ref{sec:mech} computes the first order effect of one GRPO step for a softmax policy over the sampled programs, in which reinforcing one program does not move another. Here we estimate what the same step does to held out \pass{1} through the weights of $\pi_0$, where programs and tasks share weights. Let $h$ be the gradient of held out \pass{1} with respect to the weights of the attention projections, the matrices that the adapters modify, estimated with the score function from the twenty stored $\pi_0$ samples of each held out task. Only the $227$ held out tasks in which some but not all samples pass the suite contribute. For sample $i$ of a training task, $k_i$ is the inner product of $h$ with the gradient of its log probability, the first order change of held out \pass{1} when that sample is reinforced. The step of a reward is the quantity of Section~\ref{sec:mech} with $k_i$ in the place of passing the suite, the mean over the groups of four of the advantage times $k_i$. We computed it on the $\pi_0$ samples behind the clusters of $1{,}000$ training tasks, of which $112$ have a sample that passes the suite. Intervals combine a bootstrap over the training tasks with a jackknife over eight parts of the held out tasks. Nothing is trained or sampled.

The measurement sees the basic effect. In the $112$ tasks, the samples that pass the suite have a $k_i$ that is $0.80$ standard deviations above that of the samples that fail it ($95\%$ interval $[0.52, 1.09]$).

Table~\ref{tab:network} gives the step with the normalized advantage of GRPO when the three tests are drawn in every possible way from the clusters of at least three tests, so that only the number of clusters changes. The calculation of Section~\ref{sec:mech} gives $1.22$ and $1.35$ times the step of one cluster for two and three clusters. Through the weights the step is $0.96$ times that of one cluster for two clusters ($[0.89, 1.03]$) and $0.83$ times for three ($[0.65, 1.01]$). Without the division by the standard deviation of the group the three steps are equal by construction. In the $112$ tasks with a sample that passes the suite, three clusters give a larger step than one in $71\%$ of the tasks.

For the three tests that each arm reads, the calculation of Section~\ref{sec:mech} on these $1{,}000$ tasks gives a step of the diverse reward $1.34$ times that of the redundant reward ($[1.24, 1.46]$), close to the $1.36$ of all training tasks. Through the weights it is $0.77$ times ($[0.57, 0.97]$), and $0.81$ times ($[0.61, 1.00]$) once divided by the same ratio without the normalization, which the single draw of clusters leaves at $0.95$. Scaling the gradient of every weight matrix to unit root mean square norm gives $0.76$ ($[0.56, 0.96]$). Relative to the redundant reward, the step is $0.95$ for two clusters, $0.78$ for random, $0.77$ for diverse and $0.70$ for matched redundant, which is not the order of the final \pass{1}. The ratio of the diverse reward to the matched redundant reward is $1.10$ ($[0.99, 1.23]$) and to the random reward $0.99$ ($[0.87, 1.10]$).

The lower step of the diverse reward comes from the $888$ tasks with no sample that passes the suite. The calculation of Section~\ref{sec:mech} is zero there for every reward. Through the weights these tasks carry $67\%$ to $76\%$ of the step of each arm, and they contribute $5.06$ to the step of the diverse reward and $7.48$ to that of the redundant reward, against $2.45$ and $2.32$ from the $112$ tasks with a sample that passes the suite. Among the samples that fail the suite, those that pass the three tests of the redundant arm have a $k_i$ that is $0.30$ standard deviations above that of the others ($[0.19, 0.41]$, $816$ tasks). The others include the samples that do not compile, and the split below attributes the difference to compiling: in these tasks the part of the step that comes from the tests is negative for every reward.

The step can be split without new gradients (Table~\ref{tab:split}). In a group of four, the centred reward of a sample is the sum of a part that separates the samples that compile from those that do not, a part from the tests passed among the samples that compile and a part from their style score. The step is the sum of the three parts, each divided by the standard deviation of the reward in the group. Half of the groups hold a sample that does not compile, and for one, two and three clusters the compile part alone is $1.04$ to $1.06$ times the step of one cluster, more than the whole step. The first step from $\pi_0$ is therefore mostly a step toward programs that compile, of nearly the same size for every reward. The part from the tests is negative, more so with more clusters.

The part from the tests is positive in the $112$ tasks with a sample that passes the suite. There, in the groups whose four samples compile, the step with three clusters is $1.48$ times that with one ($[1.27, 1.71]$) and the step with two clusters $1.29$ times ($[1.16, 1.44]$), where the calculation of Section~\ref{sec:mech} gives $1.83$ and $1.52$ for the same kind of group over the $7{,}628$ training tasks. The step of the diverse reward is $1.22$ times that of the redundant reward ($[0.92, 1.61]$), $1.70$ times that of the matched redundant reward ($[1.27, 2.73]$) and $1.35$ times that of the random reward ($[1.07, 1.87]$). In the $888$ tasks with no such sample the part from the tests is negative for one, two and three clusters and for the five arms: among the samples of a group that compile, those that pass more of the tests the reward reads have on average the lower $k_i$. Through the weights, the step follows Section~\ref{sec:mech} in the tasks where a correct program is already among the samples, and in the other tasks the part from the tests lowers held out \pass{1} to first order, more with three clusters than with one. A prediction written before this split, that the part from the tests would be larger with three clusters in the groups whose four samples compile, failed, since that part is negative there.

The first step of the model therefore does not show the advantage that the calculation of Section~\ref{sec:mech} gives the diverse reward. The estimate covers one step from $\pi_0$, plain gradient ascent on the full projection weights where the runs train rank 16 adapters with AdamW, and samples drawn at temperature $0.6$ where training samples at $1.0$. It does not say how the arms come apart over the $11{,}442$ steps of a run.

The checkpoints of the runs give a second measurement, on the training that took place. The shift of a stored $\pi_0$ sample at a checkpoint is the change of its log probability from $\pi_0$ to that checkpoint, and the mean over the held out tasks of the covariance between the shift and passing the suite is the change of held out \pass{1} that the shifts imply to first order. We computed it with forward passes for the diverse and redundant runs after $100$, $200$, $300$, $500$, $1{,}000$ and $2{,}000$ optimizer steps and for the fifteen runs at the end of training. Two checks written before the run hold. In every run the samples that pass the suite gained probability against the wrong ones. At the end of training, in each of the three seeds, the redundant run moved less than the diverse run toward the samples that the diverse tests credit more, and the interval of the pooled difference excludes zero from step $200$ to step $1{,}000$ and includes it at step $100$, at step $2{,}000$ and at the end ($[-0.030, 0.004]$). After $100$ steps the implied change is $0.86$ points for the diverse runs and $0.82$ for the redundant runs, a ratio of $1.05$ ($[1.00, 1.08]$) where the calculation of Section~\ref{sec:mech} gives $1.37$ on the held out tasks. The ratio is $0.95$ at steps $200$ and $300$ and $0.84$ at step $500$ ($[0.68, 1.04]$). The diverse runs are ahead from step $1{,}000$ ($1.22$, $[1.12, 1.33]$) to the end of training ($1.28$, $[1.24, 1.32]$), where the shifts are no longer small. The two arms therefore start at the same speed and come apart later in training.

At the end of training the policies differ as the precision of Section~\ref{sec:mech} suggests. In the $96$ training tasks with both kinds of sample, the diverse runs have raised the samples that pass the suite against the wrong samples with full credit on the three tests of the redundant arm by $4.7$ nats and the redundant runs by $3.3$, a difference of $1.4$ ($[1.0, 1.9]$) that was predicted before the run, with $3.9$ for the random runs, $3.9$ for two clusters and $3.4$ for matched redundant. The diverse runs also raise the passing samples against all wrong samples by more, $6.6$ against $5.3$ nats, so the larger separation is not confined to these programs, and it does not show that the credit they receive causes the gain. Of the predictions written before the two measurements, the one of a larger first step for the diverse reward failed in both.

\begin{table}[H]
\caption{First order step of one GRPO update from $\pi_0$, relative to three tests from one cluster, with the three tests drawn in every possible way. Left, the calculation of Section~\ref{sec:mech} on the $7{,}628$ training tasks, toward passing the suite. Right, the estimate through the weights of the model on $1{,}000$ training tasks, toward held out \pass{1}. Brackets are $95\%$ intervals.}
\label{tab:network}
\centering
\footnotesize
\begin{tabular}{lcc}
\toprule
Tests from & Softmax policy over sampled programs & Through the weights of the model \\
\midrule
One cluster & 1.00 & 1.00 \\
Two clusters & 1.22 [1.20, 1.23] & 0.96 [0.89, 1.03] \\
Three clusters & 1.35 [1.33, 1.37] & 0.83 [0.65, 1.01] \\
\bottomrule
\end{tabular}
\end{table}

\begin{table}[H]
\caption{The step through the weights of Table~\ref{tab:network}, split by part of the reward and by kind of task, in units of the step of one cluster. The compile, tests and style parts add up to the step. The last two columns give the step from the groups whose four samples compile, in the $112$ tasks with a sample of $\pi_0$ that passes the suite and in the $888$ tasks with none.}
\label{tab:split}
\centering
\footnotesize
\begin{tabular}{lcccccc}
\toprule
 & & \multicolumn{3}{c}{Part of the reward} & \multicolumn{2}{c}{Groups whose four samples compile} \\
\cmidrule(lr){3-5} \cmidrule(lr){6-7}
Tests from & Step & Compile & Tests & Style & Tasks with a passing sample & Tasks with none \\
\midrule
One cluster & 1.00 & 1.04 & $-0.13$ & 0.09 & 0.055 & $-0.085$ \\
Two clusters & 0.96 & 1.06 & $-0.18$ & 0.08 & 0.071 & $-0.154$ \\
Three clusters & 0.83 & 1.06 & $-0.31$ & 0.08 & 0.081 & $-0.296$ \\
\bottomrule
\end{tabular}
\end{table}

\section{Tasks solved and how often their samples pass}
\label{app:solved}

\pass{1} is the product of \pass{20}, the share of tasks in which at least one of the twenty samples passes the suite, and the share of the samples that pass in those tasks. Table~\ref{tab:solved} gives both for every arm, with the number of tasks by how many of their twenty samples pass. Differences are paired by task, with per task values averaged over the three training seeds and a $95\%$ task bootstrap.

The diverse and redundant arms solve about the same number of tasks at least once ($+0.42$ points of \pass{20}, $[-0.05, 0.89]$) and differ in how often their samples pass in them, $68.6\%$ against $61.1\%$ ($+7.5$ points, $[5.2, 9.8]$). The number of tasks in which all twenty samples pass is $85$ to $96$ in the three diverse runs, $68$ to $82$ in the six runs of the random and two-cluster arms and $48$ to $63$ in the six runs that read one cluster, so the fifteen runs fall into three levels ordered by the number of clusters the reward reads, without overlap. The diverse arm has $35$ more such tasks than the redundant arm ($[24, 47]$), $33$ more than the matched redundant arm ($[23, 43]$), $14$ more than the random arm ($[6, 22]$) and $15$ more than the two-cluster arm ($[7, 23]$). The two redundant arms agree on this count, at $55$ and $57$, although the matched redundant arm solves fewer tasks at least once. On the models of Appendix~\ref{app:models} the count is $122$ for the diverse run of DeepSeek against $73$ and $82$ for its redundant and matched redundant runs, and $94$ and $76$ for the diverse runs of Qwen3 against $54$ and $52$ for its redundant runs.

Table~\ref{tab:strata} splits \pass{1} by how often $\pi_0$ already solved the task. $\pi_0$ has two sets of twenty samples per held out task, the one the runs start from and an earlier one drawn with other seeds. The first defines the groups of tasks and the second gives the pass rate of $\pi_0$ in them, so the choice of the groups does not bias that column. Of the $1.45$ points between the diverse and the redundant arm, $1.10$ come from the $1{,}679$ tasks in which no sample of $\pi_0$ passes ($[0.81, 1.41]$, and $0.9$, $1.3$ and $1.1$ points in the three seeds). With the two sets swapped the number is $1.05$ ($[0.77, 1.34]$). In those tasks the diverse runs solve $91$, $111$ and $102$ tasks at least once and the redundant runs $95$, $90$ and $91$. On the $75$, $85$ and $82$ tasks that the two runs of a seed both solve, $73\%$, $72\%$ and $71\%$ of the diverse samples pass against $54\%$, $49\%$ and $50\%$ of the redundant samples, and these tasks carry $0.75$, $1.01$ and $0.92$ of the points. Most of the gain of the diverse arm is therefore on tasks that $\pi_0$ did not solve and that both arms solve at the end of training, the diverse arm more consistently.

\begin{table}[H]
\caption{Tasks solved at least once and how often their samples pass, on the $1{,}907$ held out tasks with $20$ samples per task. \pass{1}, \pass{20} and their ratio are in percent. The ratio is the share of the samples that pass in the tasks the model solves at least once. The last five columns count the tasks by how many of their twenty samples pass. Each trained arm is the mean over its three training seeds, with the minimum and maximum across seeds in brackets in the last column.}
\label{tab:solved}
\centering
\footnotesize
\setlength{\tabcolsep}{3pt}
\begin{tabular}{lccccccccc}
\toprule
 & & & & & \multicolumn{5}{c}{Tasks by number of samples that pass} \\
\cmidrule(lr){6-10}
Model & Clusters & \pass{1} & \pass{20} & Ratio & $1$ to $4$ & $5$ to $9$ & $10$ to $14$ & $15$ to $19$ & All $20$ \\
\midrule
$\pi_0$ & & 4.1 & 12.0 & 34.6 & 91 & 67 & 46 & 23 & 1 \\
Redundant & 1 & 9.5 & 15.6 & 61.1 & 72 & 38 & 40 & 93 & 55 [48, 61] \\
Matched redundant & 1 & 9.4 & 14.3 & 65.4 & 52 & 35 & 33 & 97 & 57 [50, 63] \\
Two clusters & 2 & 10.5 & 15.9 & 65.7 & 61 & 38 & 31 & 99 & 74 [68, 82] \\
Random & 2.3 & 10.3 & 15.7 & 66.1 & 59 & 36 & 38 & 90 & 76 [74, 78] \\
Diverse & 3 & 11.0 & 16.0 & 68.6 & 58 & 28 & 42 & 88 & 90 [85, 96] \\
\bottomrule
\end{tabular}
\end{table}

\begin{table}[H]
\caption{Points of \pass{1} that come from the held out tasks grouped by how many of the twenty samples of $\pi_0$ pass. The groups come from the samples the runs start from, and the $\pi_0$ column from its second set of samples. Each trained arm is the mean over its three training seeds, and the last row is paired by task with a $95\%$ interval.}
\label{tab:strata}
\centering
\footnotesize
\setlength{\tabcolsep}{3pt}
\begin{tabular}{lcccc}
\toprule
 & \multicolumn{3}{c}{Samples of $\pi_0$ that pass, of twenty} & \\
\cmidrule(lr){2-4}
Model & None & One to five & Six or more & All tasks \\
\midrule
Tasks & $1{,}679$ & 109 & 119 & $1{,}907$ \\
\midrule
$\pi_0$ & 0.12 & 0.82 & 3.46 & 4.40 \\
Redundant & 2.21 & 2.23 & 5.10 & 9.54 \\
Matched redundant & 2.44 & 2.07 & 4.86 & 9.38 \\
Two clusters & 2.86 & 2.40 & 5.21 & 10.47 \\
Random & 2.85 & 2.30 & 5.20 & 10.35 \\
Diverse & 3.31 & 2.44 & 5.24 & 10.99 \\
\midrule
Diverse minus redundant & $+1.10$ [0.81, 1.41] & $+0.21$ [0.07, 0.37] & $+0.14$ [0.02, 0.25] & $+1.45$ [1.11, 1.81] \\
\bottomrule
\end{tabular}
\end{table}

\end{document}